\documentclass{article}

\PassOptionsToPackage{main=english}{babel}
\usepackage{dharma_ai}

\setcompanylogo{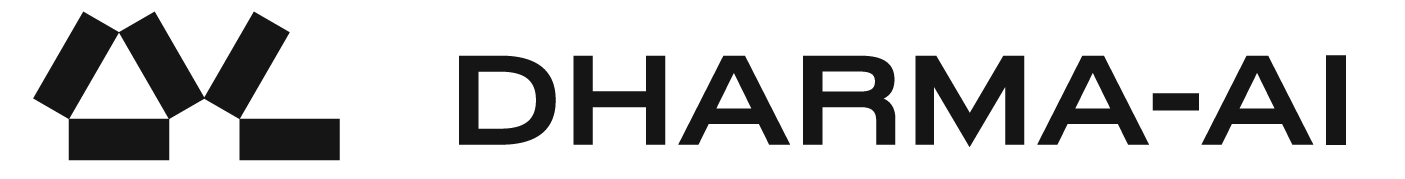}
\setcompanylogoheight{16pt}

\usepackage{microtype}
\usepackage{graphicx}
\usepackage{amsmath,amssymb,amsfonts}
\usepackage{bm}
\usepackage{booktabs}
\usepackage{array}
\usepackage{tabularx}
\usepackage{url}
\usepackage[authoryear,round]{natbib}
\usepackage{hyperref}

\definecolor{mydarkblue}{rgb}{0,0.08,0.45}
\hypersetup{
  pdftitle={Predicting End-to-End Fine-Tuning Time for Generative Language Models},
  pdfauthor={Breno Beleza, Felipe Lima, Isis Carvalho, Moises Dantas dos Santos, Gabriel Pimenta de Freitas Cardoso},
  pdfkeywords={generative language models, fine-tuning, training time prediction, gradient boosting, CatBoost, AI Factory, feature selection},
  colorlinks=true,
  linkcolor=mydarkblue,
  citecolor=mydarkblue,
  filecolor=mydarkblue,
  urlcolor=mydarkblue
}

\newcommand{\param}[1]{\texttt{#1}}

\title{Predicting End-to-End Fine-Tuning Time for Generative Language Models}

\author{
  Breno Beleza \\
  Dharma-AI \\
  \texttt{breno.beleza@dharma-ai.com} \\
  \And
  Felipe Lima \\
  Dharma-AI \\
  \texttt{felipe.lima@dharma-ai.com} \\
  \And
  Isis Carvalho \\
  Dharma-AI \\
  \texttt{isis.carvalho@dharma-ai.com} \\
  \And
  Moises Dantas dos Santos \\
  Universidade Federal da Paraíba \\
  \texttt{moises.dantas@ci.ufpb.br} \\
  \And
  Gabriel Pimenta de Freitas Cardoso \\
  Dharma-AI \\
  \texttt{gabriel.pimenta@dharma-ai.com} \\
}

\begin{document}

\maketitle

\begin{abstract}
As organizations increasingly adopt the AI Factory paradigm, in which GPU-accelerated environments serve as production infrastructure for
fine-tuning generative language models (GLMs), including large language models (LLMs) and
small language models (SLMs), unpredictable training duration becomes an operational
bottleneck. Under GPU scarcity and prohibitive compute costs, accurate estimation of
end-to-end training time becomes critical for efficient resource utilization. However,
estimating GLM fine-tuning duration is a multifactorial problem. Real-world pipelines
also add orchestration overheads, such as model loading, periodic evaluation, and checkpointing, that affect wall-clock time. Existing analytical estimates fail to capture the end-to-end duration of full jobs running on a shared, multi-tenant production cluster. We present
a machine learning-based methodology for predicting GLM fine-tuning job duration on GPU clusters, built
on a feature set encompassing model, dataset, hardware, and fine-tuning configurations known before job dispatch, including engineered features that expose these overheads.
Using  production executions lasting 1.6 to 172.4\,h (mean 23.43\,h), we compare analytical baselines with linear and gradient-boosting regressors. The best analytical baseline reaches $R^2 = 0.31$ (MAE = 12.41\,h), whereas the best predictor, based on CatBoost, achieved a mean absolute error (MAE) of 1.71\,h, a median absolute error of 0.51\,h, and a coefficient of determination ($R^2$) of 0.98 in 5-fold cross-validation. 
\end{abstract}


\section{Introduction}\label{sec:introduction}

The adoption of general-purpose large language models (LLMs) carries substantial economic and environmental costs \citep{chen2024frugalgpt, strubell2019energy}: at scale, these models consume considerable electricity, generate carbon emissions, and rely on data-center infrastructure that also uses significant amounts of water \citep{luccioni2024power, xiao2025environmental, li2025makingai}. These constraints have encouraged the use of Small Language Models (SLMs) for specialized applications, which can reduce both monetary and environmental costs for suitable tasks \citep{garg2025emissions}. Although there is no universally accepted size threshold for SLMs, this study considers models with up to 15 billion parameters \citep{wang2025smlsurvey}.

Because of their smaller resource requirements, SLMs can be fine-tuned for a specific domain at lower cost, becoming Specialized SLMs (SSLMs) with better task performance \citep{cheng2024adapting, longpre2023flan} and fewer hallucinations \citep{tian2024factuality}. Their compact size also makes on-premise deployment practical, so sensitive inputs need not be sent to external providers, which reduces privacy risks \citep{zheng2025edge, liu2024mobilellm, yan2025privacy}.

The transition from generalist services to specialized models increases demand for
infrastructure that can execute model-development pipelines efficiently and at scale. The
emerging \textit{AI Factory} view treats model development as a repeatable production
lifecycle that combines scalable compute with MLOps orchestration for continuous training,
evaluation, versioning, deployment, monitoring, and refinement
\cite{patel2023aimodelfactory,kreuzberger2023mlops}. This industrialization is also reflected
in architectures designed to scale AI applications in Industry 4.0
environments \cite{wan2021aidrivenfactory}.

Efficient operation of these pipelines is particularly important because advanced GPU
capacity is expensive, limited, and unevenly available amid rapidly growing compute demand,
semiconductor supply-chain constraints, and the concentration of high-performance
accelerators among a small number of hyperscale cloud providers \cite{lehdonvirta2024compute,luitse2024platform,xiong2025semiconductor}. 
These constraints make careful resource allocation and scheduling essential for efficient infrastructure
utilization. Therefore, reliable training-time estimates are critical, as estimation errors can
lengthen queues, delay experimentation, compromise delivery windows, and leave costly
computational resources underutilized.

A common first approximation estimates training time from the arithmetic workload and the effective throughput of the allocated GPUs \cite{hoffmann2022chinchilla}. This compute-only estimate, however, is not end-to-end wall-clock time: job initialization and checkpoint loading, inter-GPU communication and network contention, and checkpoint serialization and storage I/O add substantial, configuration-dependent delays \cite{maurya2024datastates,cao2024crux,chen2026datapipelines} that do not scale uniformly with workload or GPU count. Executions with similar nominal computational cost can therefore differ materially in duration, limiting the usefulness of compute-only estimates for scheduling. Reliable end-to-end prediction must account both for the nominal workload (model size, token volumes, sequence length, optimization steps, and estimated FLOPs \cite{hoffmann2022chinchilla,isaev2023calculon}) and for how it is executed: fine-tuning regime \cite{xu2026peft}, batch configuration, GPU parallelism, software stack, orchestration, and infrastructure profile.

Machine-learning regressors can learn these interactions from historical executions without imposing a fixed analytical relationship between configuration and runtime. This motivates the evaluation of linear baselines and tree-based gradient-boosting models because boosted trees can approximate nonlinear functions and capture complex feature interactions \cite{friedman2001gradientboosting}.

This work addresses the challenge of predicting the end-to-end duration of Supervised Fine-Tuning (SFT) jobs for pretrained generative language models with up to 15 billion parameters, using execution logs from a real corporate environment that cover different model families, hyperparameter configurations, and fine-tuning techniques. By modeling how these factors relate to the observed end-to-end duration, this work aims to reduce operational uncertainty and make GPU utilization more predictable in HPC infrastructures compatible with the AI Factory paradigm. As Section~\ref{sec:trabalhosRelacionados} details, existing runtime-prediction studies address narrower targets: steps to convergence, single-iteration latency, or kernel-level performance. The novelty of this work lies not in a new regression algorithm but in a reusable methodology that reframes end-to-end fine-tuning duration as a supervised learning problem, combining overhead-aware feature engineering, multicollinearity-aware feature selection, and interpretability in a single pipeline validated against production telemetry from a real AI Factory deployment. The main contributions of this paper are:

\begin{itemize}
    \item \textbf{An end-to-end formulation of training-time prediction}: From real
    operational logs, we identify, engineer, and select features that capture I/O,
    communication, and orchestration overheads, producing a supervised dataset suited to
    the regression task.
    \item \textbf{A wall-clock time predictor based on gradient boosting}: After a systematic
    feature-selection and hyperparameter search, we compare several regression models and
    obtain a CatBoost-based predictor that estimates execution time from hardware
    allocation, model architecture, and training configuration, including the number of
    GPUs, fine-tuning regime, and model size.
    \item \textbf{An evaluation on real production data}: Rather than relying on simulated
    environments or theoretical estimates, we evaluate the predictor on heterogeneous
    SFT executions from a corporate AI Factory, using 5-fold stratified cross-validation,
    and apply SHAP-based interpretability to identify the factors that most influence GLM
    training time.
\end{itemize}

\section{Background}

\subsection{Transformer Compute Baseline}\label{sec:baseline}

For a dense Transformer, most arithmetic work in each layer comes from the matrix
multiplications in the attention projections and feed-forward blocks. If one optimization
step processes $D_{\mathrm{step}}$ non-padding tokens across all devices, a common
leading-order approximation assigns approximately $2P D_{\mathrm{step}}$ floating-point
operations (FLOPs) to the forward pass and $4P D_{\mathrm{step}}$ to backpropagation, where
$P$ is the number of model parameters \cite{hoffmann2022chinchilla}.
Here, $D=\sum D_{\mathrm{step}}$ is the cumulative number of non-padding training tokens processed over all optimization steps and epochs,  therefore:
\begin{equation}
C_{\text{training}} \approx 6 \cdot P \cdot D
\end{equation}
This approximation captures the dominant parameter-dependent operations but not every term
in the Transformer computation graph. In particular, standard scaled dot-product attention,
\begin{equation}
    \text{Attention}(Q, K, V) =
    \text{softmax}\!\left(\frac{QK^T}{\sqrt{d_k}}\right)V,
\end{equation}
forms an attention-score matrix that is quadratic in sequence length
\cite{vaswani2017attention}. Its relative contribution depends on model dimensions and
sequence length, and I/O-aware implementations can avoid materializing the full matrix
without changing the exact attention result \cite{dao2022flashattention}. Thus, $6PD$ is a
useful compute baseline rather than an exact operation count for every architecture and
configuration.

Dividing this arithmetic workload by the effective aggregate GPU throughput yields the
theoretical training-loop time:
\begin{equation}
\label{eq:tempo_teorico}
T_{\text{theoretical}} = \frac{6 \cdot P \cdot D}{N_{\text{GPU}} \cdot
\text{FLOPS}_{\text{peak}} \cdot \text{MFU}}
\end{equation}
where $N_{\text{GPU}}$ is the number of allocated GPUs, $\text{FLOPS}_{\text{peak}}$ is the peak throughput of one GPU and Model FLOPs
Utilization (MFU) is the ratio of achieved model FLOPs to aggregate peak throughput
\cite{chowdhery2022palm}. Equation~\eqref{eq:tempo_teorico} consequently assumes that work is
balanced across GPUs and compresses kernel efficiency, memory stalls, and other
training-loop effects into a single MFU value.
Section~\ref{sec:theoretical_baseline} separately describes the operational heuristic used
in the experimental baseline to represent recurring evaluation work. The following factors
explain why even the training-loop cost can depart from this closed-form estimate.

\subsection{Training Regime}

The $6PD$ approximation is derived for full-parameter training. In Full Fine-Tuning (FFT),
all pretrained parameters receive gradients and optimizer updates, requiring storage for
parameters, gradients, optimizer states, and saved activations. Parameter-Efficient
Fine-Tuning (PEFT) instead freezes most pretrained weights and updates a much smaller set of
parameters, reducing gradient and optimizer-state storage and some backward-pass work
\cite{xu2026peft}. The frozen backbone must still execute the forward pass and propagate
activations to the trainable components, so PEFT runtime does not decrease in direct
proportion to the number of trainable parameters.

Low-Rank Adaptation (LoRA), a widely used PEFT method, represents the update to a pretrained
weight matrix $W_0 \in \mathbb{R}^{d \times k}$ through a low-rank decomposition
\cite{hu2022lora}:
\begin{equation}
\label{eq:lora_weights}
    W = W_0 + \Delta W = W_0 + BA
\end{equation}
where $B \in \mathbb{R}^{d \times r}$, $A \in \mathbb{R}^{r \times k}$, and rank $r \ll
\min(d, k)$. During training, $W_0$ remains frozen while only $A$ and $B$ receive parameter
updates. The rank and target modules determine the adapter parameter count and associated
gradient and optimizer-state volumes, but their wall-clock effect remains dependent on the
implementation and workload. Full fine-tuning and PEFT can also differ in adaptation quality,
so both regimes remain relevant to the workloads studied here \cite{biderman2024loralearns}.

\subsection{Execution-Stack Efficiency}\label{sec:libraries}

Equal workloads can have different wall-clock times because the execution stack determines how efficiently operations use the GPU: kernel fusion, numerical precision, activation recomputation, and attention implementation change memory traffic and achieved throughput \citep{dao2022flashattention, isaev2023calculon}. Equation~\eqref{eq:tempo_teorico} captures these effects only through MFU, which is therefore specific to each workload and software--hardware combination rather than a universal constant. The executions studied here use Hugging Face Transformers \citep{wolf2020transformers} and Unsloth \citep{unsloth2025}; since no independent evaluation establishes a fixed speedup between them, we model the training stack as a categorical feature rather than assuming one.

\subsection{Distributed Training}

Equation~\eqref{eq:tempo_teorico} assumes linear scaling with $N_{\text{GPU}}$, but data, tensor, and pipeline parallelism \citep{isaev2023calculon} and ZeRO partitioning \citep{rajbhandari2020zero} add communication and synchronization costs, so adding GPUs does not guarantee a proportional speedup. Evaluation, checkpointing, model loading, and shared-infrastructure contention add further work outside the training loop, which motivates the overhead-aware formulation of this paper.

\subsection{Related Works}\label{sec:trabalhosRelacionados}

Although cost and performance prediction in the cloud is a recurring topic in systems
research, the literature on deep learning training time prediction is distributed across
distinct and not always comparable sub-problems. Part of the work estimates the total
runtime of a job, another part focuses on the number of steps to convergence, and a third
focuses on the latency of a single training iteration on specific hardware. This distinction
is relevant because time per iteration, throughput, and optimization steps capture
complementary aspects of the problem but do not necessarily equate to the total wall-clock
time of a real execution.

\citet{dube2019aigauge} propose AI Gauge, a service for estimating runtime and cost of cloud training
based on historical job traces and continuously calibrated models.
This work is closest to ours in treating total execution duration in cloud environments,
recognizing that hardware, hyperparameters, and parallelism interact in non-trivial ways.
Both approaches use batch size, number of epochs, dataset size, GPU count, and training framework. The difference is AI Gauge additionally encodes network type and GPU type, whereas our predictor adds fine-tuning descriptors such as PEFT settings, evaluation cadence, and checkpoint persistence. Unfortunately, AI Gauge could not be included as comparison because it is a proprietary solution and its code is not available.

\citet{zancato2020predicting} investigate training time prediction in terms of optimization steps needed
to reach a loss threshold without executing full fine-tuning.
The contribution is relevant for demonstrating that convergence dynamics can be predicted
in advance; however, the target is the number of iterations to convergence in a controlled
scenario, not the total wall-clock of the job in a production environment, where the
observed duration involves overhead factors inherent to end-to-end training execution.

\citet{yu2021habitat} present Habitat, which estimates the execution time of a single training
iteration by transposing measurements between different GPUs. By
operating at this granularity, however, it does not cover end-to-end job time, which
includes peripheral steps such as data loading, periodic evaluation, and artifact
persistence. Similarly, \citet{lee2025neusight} present NeuSight, which predicts training and inference
latency on previously unseen GPUs, decomposing latency into
fundamental execution components. Still, its unit of analysis remains tied to kernel
computational performance, not the total duration of real training campaigns subject to
evaluation policies, checkpointing, cold start, and corporate environment orchestration.

A complementary line of work pursues analytical modeling. Calculon \citep{isaev2023calculon} projects the per-step training time of large language models from architecture, system, and parallelism inputs, explicitly modeling compute, memory, and communication, and reports a 3.65\% average error against measured Megatron batch times. Its unit of analysis, however, is the optimization step rather than the job: evaluation scheduling, checkpoint I/O, framework-specific kernels, and shared-pool contention lie outside its formulation. As the strongest analytical alternative compatible with our configuration descriptors, we adopt it as a second baseline (Sections~\ref{sec:calculon_baseline} and~\ref{sec:model_comparison}).

In summary, the reviewed works isolate a specific dimension of the problem (convergence, iteration, kernel latency, or a fixed analytical cost model), whereas this study targets total wall-clock time, including orchestration, initialization, evaluation, and checkpointing overheads.

\section{Methodology}

\subsection{Data Curation and Exploratory Data Analysis}

The data used in this work come from operational logs of real Supervised Fine-Tuning (SFT)
executions conducted in a corporate environment for a variety of distinct problems. From
the total set of available executions, a subset of 272 executions was selected. The selected executions
nonetheless represent a significant volume of GLM training, equivalent to approximately 7,382 hours
of NVIDIA H200 GPU usage. The data were collected under real production conditions from a logging system, ensuring high dataset quality with detailed records
of configurations, hyperparameters, and execution metrics. The
complete feature derivation formulas (Appendix~\ref{ap:formulas_features}), feature selection
procedure (Section~\ref{sec:predictor_training}), and hyperparameter search spaces and final
configurations (Appendix~\ref{ap:fs_hiperparams}) are reported in full so that the pipeline can be
independently replicated on execution-log datasets of equivalent structure.

\begin{figure}[!t]
\includegraphics[width=0.6\linewidth]{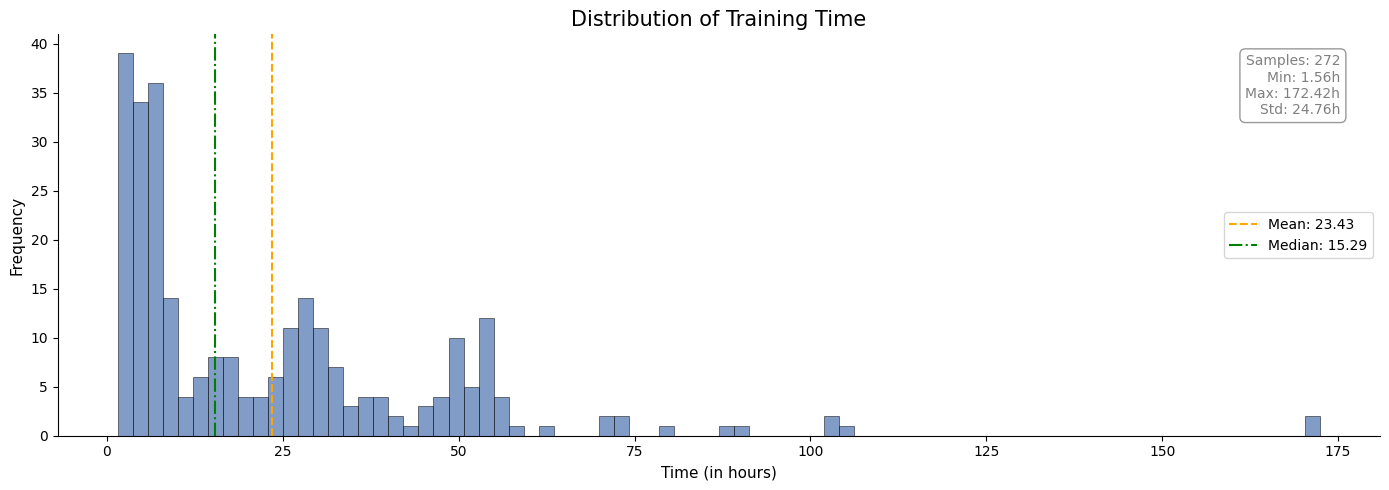}
\caption{Distribution of training time in the experimental dataset.}
\label{fig:tempo_dist}
\end{figure}

The target variable ``time'' is the elapsed time between the \textsc{running} and \textsc{done} status events recorded by the orchestration platform for each job. The \textsc{running} event marks the moment the job is assigned a worker pod with its GPUs, so time spent waiting in the queue is excluded. The interval includes environment setup (repository cloning and dependency installation), downloading and loading the model and the training and validation datasets, dataset tokenization, training with periodic evaluations and partial checkpoint uploads, and the upload of the final model to object storage. These are stages frequently overlooked by theoretical estimates. In the collected data, execution time ranges from 1.6 to 172.4 hours, with a mean of 23.43 hours and a median of 15.29 hours, as illustrated by the distribution shown in Fig.~\ref{fig:tempo_dist}.

\subsection{Hardware Configuration}\label{sec:hardware}

All training runs in this study used NVIDIA H200 GPUs, which provide 141 GB of HBM3e memory and 4.8 TB/s of memory bandwidth \cite{nvidia2024h200}. Holding the accelerator model constant lets the evaluation focus on variation arising from model, data, training, and orchestration configurations; the implications for other hardware are discussed in Section~\ref{sec:limitations}.

Although individual jobs were configured with 1, 2, or 4 GPUs, these allocations were drawn
from a shared production pool of 8 to 32 H200 GPUs spanning 1 to 4 physical nodes,
concurrently serving other training and inference workloads. The observed execution time
therefore reflects multi-tenant contention, e.g., network sharing and storage
I/O contention induced by co-located jobs, rather than an idealized
single-tenant, single-node measurement, aligning the dataset with the distributed-system
challenges motivated in Section~\ref{sec:introduction}.

\subsection{Feature Extraction and Engineering}

The predictor draws on two groups of features: variables extracted directly from the execution logs, and variables engineered in this work to expose the pipeline stages that contribute to total execution time. Table~\ref{tab:features_extraidas} lists the extracted features, with their types and descriptions, and Table~\ref{tab:features_criadas} lists the engineered ones; the derivation formulas, where applicable, are given in Appendix~\ref{ap:formulas_features}.

\begin{table}[!tb]
\centering
\caption{Description of parameters used as predictive model features.}
\label{tab:features_extraidas}
\footnotesize
\setlength{\tabcolsep}{3pt}
\renewcommand{\arraystretch}{1.0}
\begin{tabularx}{\linewidth}{
  >{\raggedright\arraybackslash}p{4.9cm}
  >{\raggedright\arraybackslash}p{1.7cm}
  X}
\toprule
\textbf{Parameter} & \textbf{Type} & \textbf{Description} \\
\midrule
\multicolumn{3}{l}{\textit{Infrastructure characteristics}} \\
\param{num\_gpus} & \texttt{int} & Number of GPUs used (1, 2, or 4). \\
\midrule
\multicolumn{3}{l}{\textit{Dataset sizes}} \\
\param{len\_train} & \texttt{int} & Number of samples in the training dataset. \\
\param{len\_eval} & \texttt{int} & Number of samples in the evaluation dataset. \\
\midrule
\multicolumn{3}{l}{\textit{Fine-tuning regime}} \\
\param{full\_finetuning} & \texttt{bool} & Indicates FFT (True) or LoRA (False). \\
\param{continue\_peft\_training} & \texttt{bool} & Whether training continues a previously completed LoRA run. \\
\param{quantization\_4bit} & \texttt{bool} & Whether 4-bit quantization is used during training. \\
\midrule
\multicolumn{3}{l}{\textit{Operational training characteristics}} \\
\param{trainer} & \texttt{cat.} & Training framework (Unsloth or HuggingFace). \\
\param{model\_type} & \texttt{cat.} & Type of trained model (language or multimodal). \\
\param{model\_needs\_download} & \texttt{bool} & Whether the base model must be downloaded, adding overhead. \\
\midrule
\multicolumn{3}{l}{\textit{Training hyperparameters}} \\
\param{per\_device\_\allowbreak train\_batch\_size} & \texttt{int} & Training batch size per GPU. \\
\param{per\_device\_eval\_batch\_size} & \texttt{int} & Evaluation batch size per GPU. \\
\param{gradient\_\allowbreak accumulation\_steps} & \texttt{int} & Steps over which gradients accumulate before the backward pass. \\
\param{max\_steps} & \texttt{int} & Total number of training steps. \\
\param{num\_train\_epochs} & \texttt{int/}\allowbreak\texttt{float} & Number of training epochs; derived from \param{max\_steps} when it is set (Appendix~\ref{ap:formulas_features}). \\
\param{gradient\_checkpointing} & \texttt{bool} & Activation recomputation: less VRAM, more training time. \\
\param{max\_seq\_length} & \texttt{int} & Maximum tokens per sample (prompt + output) during fine-tuning. \\
\midrule
\multicolumn{3}{l}{\textit{Evaluation and checkpoint saving control}} \\
\param{eval\_steps} & \texttt{int} & Steps between consecutive evaluation cycles. \\
\param{eval\_delay} & \texttt{int} & Steps to wait before the first evaluation. \\
\param{save\_steps} & \texttt{int} & Steps between consecutive checkpoint saves. \\
\midrule
\multicolumn{3}{l}{\textit{LoRA training configuration}} \\
\param{peft\_r} & \texttt{int} & Rank of the LoRA matrices. For FFT runs, an equivalent rank is estimated analytically (Appendix~\ref{ap:demonstracao}), so the feature applies to both regimes. \\
\param{peft\_target\_modules} & list & Architecture modules to which LoRA training is applied. \\
\bottomrule
\end{tabularx}
\end{table}

\begin{table}[!tb]
\centering
\caption{Features created during the feature engineering process.}
\label{tab:features_criadas}
\footnotesize
\setlength{\tabcolsep}{3pt}
\renewcommand{\arraystretch}{1.0}
\begin{tabularx}{\linewidth}{@{}
  >{\raggedright\arraybackslash}p{4.9cm}
  >{\raggedright\arraybackslash}p{1.7cm}
  X@{}}
\toprule
\textbf{Feature} & \textbf{Type} & \textbf{Description} \\
\midrule
\param{num\_all\_params} & \texttt{float} & Total base model parameters in billions, independent of fine-tuning regime. \\
\param{num\_trainable\_params} & \texttt{float} & Parameters effectively trained in billions. For FFT, equals \param{num\_all\_params}; for LoRA, only the low-rank matrix elements. \\
\param{num\_steps} & \texttt{int} & Approximation of total optimization steps, capturing total training processing volume. \\
\param{num\_train\_data} & \texttt{float} & Approximate total samples processed during training (excluding evaluation). \\
\param{num\_train\_data\_per\_gpu} & \texttt{float} & Total training samples processed per GPU. \\
\param{num\_train\_epochs\_per\_gpu} & \texttt{float} & Epochs executed per GPU. \\
\param{num\_eval\_data} & \texttt{float} & Approximate total samples processed in evaluations throughout training. Direct proxy of evaluation overhead. \\
\param{num\_saves} & \texttt{int} & Approximate number of checkpoints saved, capturing serialization and I/O overhead. \\
\param{num\_params\_saved} & \texttt{float} & Total trainable parameters in billions persisted in checkpoints throughout training. \\
\param{batch\_eval\_size\_percent} & \texttt{float} & Ratio of evaluation batch size to total samples processed in evaluation. \\
\param{batch\_train\_size\_percent} & \texttt{float} & Ratio of per-device training batch size to total training samples processed. \\
\param{accumulation\_steps\_percent} & \texttt{float} & Ratio of gradient accumulation steps to total training samples. \\
\param{num\_gpus*batch\_train} & \texttt{int} & Total training batch size across all GPUs. \\
\param{num\_gpus*\allowbreak batch\_train\_\allowbreak percent} & \texttt{float} & Ratio of total training batch (all GPUs) to total training samples. \\
\param{total\_train\_tokens} & \texttt{float} & Approximate total training tokens. \param{train\_tokens} is estimated via tokenization using the most frequently used model per dataset. \\
\param{total\_train\_tokens\_per\_gpu} & \texttt{float} & Total training tokens per GPU. \\
\param{total\_eval\_tokens} & \texttt{float} & Approximate total validation tokens, estimated analogously to training tokens. \\
\param{total\_tokens} & \texttt{float} & Total tokens used in training and validation. \\
\param{baseline\_time} & \texttt{float} & Theoretical training-loop time in hours, from Eq.~\eqref{eq:tempo_teorico}. \\
\bottomrule
\end{tabularx}
\end{table}

All features listed in Tables~\ref{tab:features_extraidas} and~\ref{tab:features_criadas}
are derived exclusively from configuration parameters and model metadata available prior to
the start of training, e.g., hyperparameters, dataset sizes, model identifiers, and hardware
allocation, rather than from runtime logs or intermediate execution artifacts. Features that
describe operational aspects of the run, such as \texttt{num\_eval\_data},
\texttt{num\_saves}, and \texttt{num\_params\_saved}, are computed analytically from the
corresponding step-count configuration (\texttt{eval\_steps}, \texttt{save\_steps},
\texttt{max\_steps}) fixed at submission time, following the formulas given in
Appendix~\ref{ap:formulas_features}. Every predictor input is therefore computable before job
dispatch, consistent with the target use case of pre-execution scheduling and resource
allocation.

The problem was formulated as supervised regression: given a feature vector $x$ extracted from the training configuration and model metadata, the goal is to estimate $\hat{t} = f(x)$, where $t$ denotes the observed total execution time.

\subsection{Analytical Baseline: FLOPs-based}\label{sec:theoretical_baseline}

The theoretical time estimate is obtained by dividing the total floating-point operations
(FLOPs) required by training by the effective processing capacity of the allocated
infrastructure, per Equation~\eqref{eq:tempo_teorico}. In that derivation, $D$ contains
training tokens only. For the operational baseline evaluated here, we instead use
$D_{\mathrm{operational}}=D_{\mathrm{train}}+D_{\mathrm{eval}}$ so that one scalar also
reflects the recurring evaluation load configured before execution. Here, $D_{\mathrm{train}}$ is
the quantity $D$ of Eq.~\eqref{eq:tempo_teorico} (\texttt{total\_train\_tokens}, accumulated over
all epochs), and $D_{\mathrm{eval}}$ is the evaluation-token volume accumulated over all scheduled
evaluation cycles (\texttt{total\_eval\_tokens}); both are computed as described in
Appendix~\ref{ap:formulas_features}. This is deliberately a
coarse heuristic: evaluation is primarily forward computation and therefore does not incur
the same per-token cost as full forward-and-backward training. The learned models retain
separate training- and evaluation-volume features and are not constrained by this
approximation.

MFU is workload-specific rather than a universal constant. Published large-scale systems
report values such as 46.2\% for PaLM 540B and 55.2\% for MegaScale under their respective
configurations \cite{chowdhery2022palm,jiang2024megascale}. We therefore test MFU values from
0.25 to 0.65 in increments of 0.01 as a sensitivity sweep. Besides serving as a standalone baseline,
the estimate with MFU $=0.45$ is also given to the learned models as the input feature
\texttt{baseline\_time} (in hours). This lets the regressors start from the
compute-only estimate and combine it with the evaluation, checkpointing, and configuration
features to predict end-to-end time.

\subsection{Analytical Baseline: Calculon}
\label{sec:calculon_baseline}

To complement the closed-form estimate of Section~\ref{sec:baseline} and its adjustment to our end-to-end scenario of Section~\ref{sec:theoretical_baseline}, a second and considerably stronger analytical baseline was built with Calculon \cite{isaev2023calculon}, which constructs an explicit layer graph of the transformer and accounts for compute, memory traffic, and inter-device communication under a declared parallelism strategy, batch size, and optimizations such as activation recomputation. Calculon models full-parameter training of Megatron-style Transformers, so two gaps had to be closed: it does not represent parameter-efficient fine-tuning (PEFT), used in 83\% of the executions in this dataset \cite{xu2026peft}, and it lacks the newer attention kernels used by the evaluated model families.

We therefore extended the public implementation with LoRA \citep{hu2022lora}, grouped-query attention \citep{ainslie2023gqa}, and fused attention \citep{dao2022flashattention}, set the precision to bfloat16, and mapped the gated SwiGLU block onto Calculon's two-matrix formulation. None of the extensions changes the original behavior, and the tool's validation suite still reproduces its reported errors.

Because Calculon returns the duration of a single optimization step, the end-to-end estimate
is obtained by multiplying that duration by the number of steps each run executed. The tool
charges every sample the same sequence length, which was set to the mean token count measured
per sample, capped at the configured \texttt{max\_seq\_length}. This keeps the token volume
consistent with the estimate of Section~\ref{sec:baseline}, which is likewise computed from
measured token counts rather than from the configured maximum.

\subsection{Proposed Predictive Pipeline}
\label{sec:predictor_training}

All categorical and boolean variables were encoded with one-hot encoding, treating unknown
categories as null vectors. Numerical variables were normalized using scikit-learn's
\texttt{StandardScaler} \cite{pedregosa2011scikit}. Four regression models were tested:
Linear Regression \cite{hastie2009simple_regressors}, Ridge Regression
\cite{hastie2009simple_regressors}, XGBoost \cite{chen2016xgboost}, and CatBoost
\cite{prokhorenkova2018catboost}. Neural regressors were excluded because the dataset
contains only 272 tabular observations, while conventional deep
architectures typically require more data and tuning than tree ensembles to be competitive on tabular benchmarks
\cite{grinsztajn2022tree,shwartzziv2022tabular}. Performance was measured via 5-fold
cross-validation (StratifiedKFold, data stratified into 10 quantile-based bins), reporting
the mean and standard deviation of the coefficient of determination ($R^2$), the root mean
squared error (RMSE), and the mean absolute error (MAE), as implemented in scikit-learn
\cite{pedregosa2011scikit}.

Several engineered predictors are transformations of the same configuration variables,
creating substantial dependence and potential redundancy. In linear models,
multicollinearity can inflate coefficient variance and hinder interpretation
\cite{farrar1967multicollinearity}. However, high pairwise correlation alone does not
establish that one feature can be removed without predictive loss: apparently redundant
variables may retain complementary information, and correlated predictors can substitute
for one another and redistribute importance in tree ensembles
\cite{guyon2003featureselection,gregorutti2017correlation}. We therefore do not discard
correlated features a priori. Instead, correlation-based filtering is treated as an
empirical preprocessing strategy, and complete and filtered feature sets are compared
through cross-validation and permutation importance
\cite{fisher2019permutationimportance}. Two pre-selection strategies were combined with
permutation importance. The two pre-selected sets themselves, taken without further selection, were also kept as candidate configurations, giving 18 in total:

\begin{itemize}
    \item \textbf{FS1}: Greedy correlation removal: pairs of numerical features with
    Pearson correlation $|\rho| \geq 0.80$ are identified iteratively; at each step, the
    feature involved in the greatest number of violating pairs is removed.
    \item \textbf{FS2}: Mutual information-guided removal
    \cite{kraskov2004mutualinformation} follows FS1 logic, but when resolving a violating
    pair, discards the feature with lower mutual information with the target variable (via
    $k$-NN estimator with $k=5$).
\end{itemize}

Permutation importance \cite{fisher2019permutationimportance} was applied to each
pre-selected subset using each of the four regression models as reference models (100
repetitions per model, totaling 8 experiments). For each experiment, the model produced two
feature subsets: one with the top 20 features and one with the top 25 features by
permutation importance. This yields 16 permutation-based subsets, which together with the
FS1 and FS2 sets make up the 18 configurations. Each configuration was evaluated via stratified 5-fold CV
and the one with the lowest MAE was selected per model. With the feature subset defined,
an exhaustive Grid Search with 5-fold stratified CV was conducted using MAE as the
criterion (except for Linear Regression, which has no significant hyperparameters to tune).
The search spaces (960 combinations for XGBoost, 2,160 for CatBoost, and 7 values of
\texttt{alpha} for Ridge Regression) and the resulting configurations are reported in
Appendix~\ref{ap:fs_hiperparams}.

A separate learning-curve analysis was conducted to examine sensitivity to training-set
size. CatBoost was trained using 30\%, 50\%, 70\%, 85\%, and 100\% of the training
partition while a fixed 20\% holdout set was retained for evaluation.
\section{Experiments and Results}

\subsection{Exploratory Data Analysis}

\begin{figure}[!t]
\centering
\includegraphics[width=0.54\linewidth]{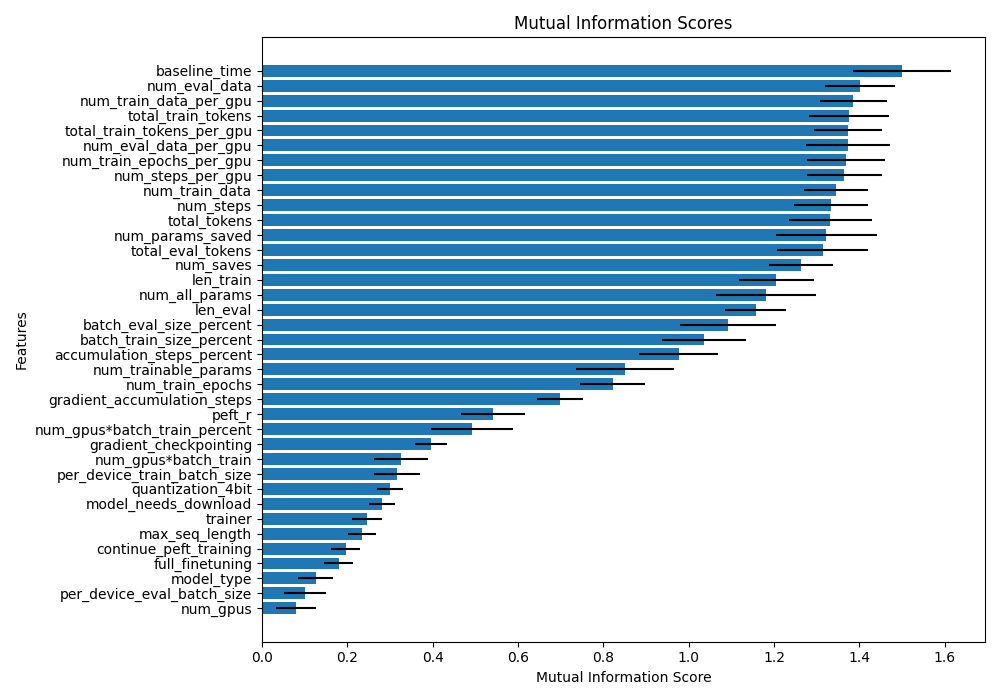}
\caption{Mutual information between features and training time for the full dataset.}
\label{fig:mi_score_full}
\end{figure}

Fig.~\ref{fig:mi_score_full} shows the mutual information relationship of available
features with training time. The theoretical estimate
(\texttt{baseline\_time}) is the most individually informative variable.
The other informative features correspond to the main phases of an end-to-end run: the
training load (\texttt{num\_train\_data\_per\_gpu}, \texttt{total\_train\_tokens}, and
\texttt{num\_train\_epochs\_per\_gpu}) represents the training computation; the volume of
validation data (\texttt{num\_eval\_data}) represents the periodic evaluation work; and artifact
persistence, captured by \texttt{num\_params\_saved} and \texttt{num\_saves}, represents
checkpoint serialization and storage. Mutual information measures statistical dependence with
training time, not causal effects, but this correspondence between the most informative features
and the phases of a run is consistent with the end-to-end formulation adopted here. 
Categorical and boolean features characterizing training type appear at the bottom of the
ranking.

\begin{figure}[t]
\centering
\includegraphics[width=0.54\linewidth]{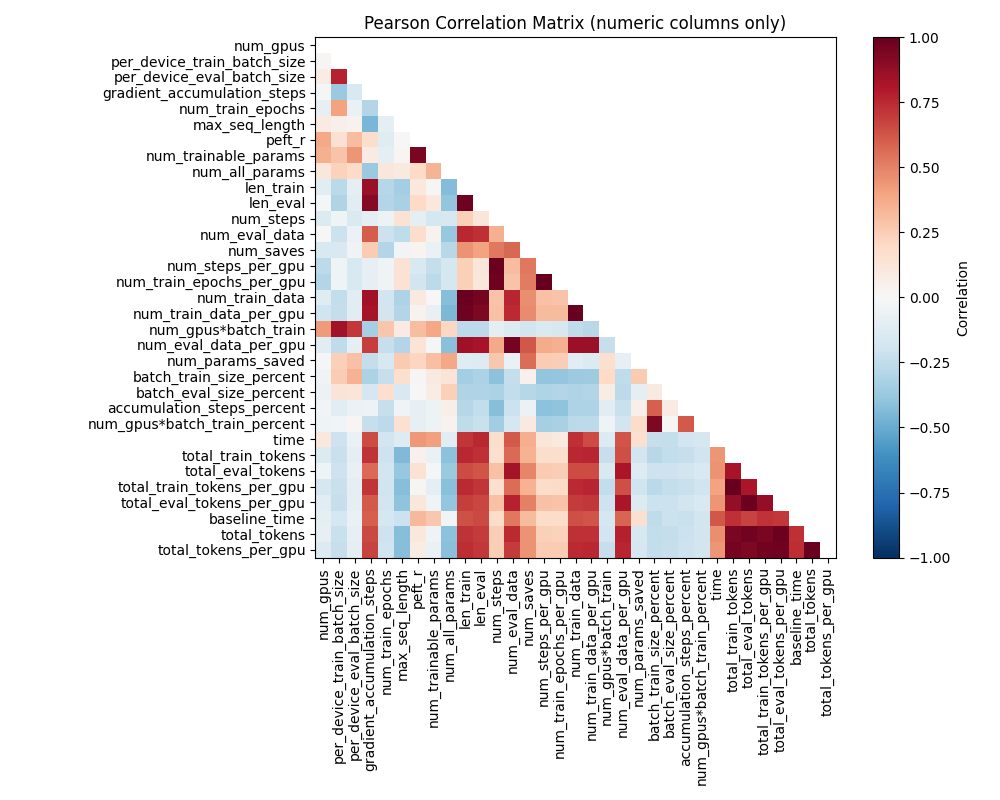}
\caption{Pearson correlation matrix for all numerical variable pairs and target variable in
the full dataset.}
\label{fig:corr_full}
\end{figure}

The Pearson correlation matrix of the numerical variables (Fig.~\ref{fig:corr_full}) shows dense blocks of highly correlated predictors, largely variables derived from one another by construction; such correlation identifies overlapping information but does not by itself justify removing any member \cite{guyon2003featureselection,gregorutti2017correlation}.

\subsection{Feature Selection and Hyperparameter Tuning}

The complete feature selection results (best subset per model via permutation importance,
starting from FS1 and FS2 subsets), the hyperparameter search spaces, and the final
configurations obtained via Grid Search for all models are presented in
Appendix~\ref{ap:fs_hiperparams}.

\subsection{Model Comparison and Predictive Performance}
\label{sec:model_comparison}

\begin{table}[!t]
\centering
\caption{Comparative performance of baseline and regression models (5-fold CV). The Baseline and Calculon rows are analytical and involve no fitting.}
\label{tab:resultados}
\footnotesize
\begin{tabular}{lccc}
\toprule
\textbf{Model} & $\bm{R^2}$ & \textbf{RMSE} & \textbf{MAE (h)} \\
\midrule
Baseline(MFU30\%)  & 0.31  & 20.45 & 12.41 \\
Baseline(MFU45\%)  & 0.18  & 22.38 & 13.01 \\
Baseline(MFU60\%)  & 0.01 & 24.56 & 14.62 \\
Calculon             & $-0.51$ & 30.40 & 20.36 \\
LinearRegressor      & 0.69$\pm$0.14 & 13.52$\pm$4.23 & 7.52$\pm$0.49 \\
RidgeRegressor       & 0.73$\pm$0.09 & 12.72$\pm$3.70 & 7.23$\pm$0.68 \\
CatBoostRegressor    & \textbf{0.98$\pm$0.01} & 
                       \textbf{3.52$\pm$0.78} & \textbf{1.71$\pm$0.33} \\
XGBoostRegressor     & 0.97$\pm$0.01 & 4.18$\pm$1.17 & 1.95$\pm$0.32 \\
\bottomrule
\end{tabular}
\end{table}

Table~\ref{tab:resultados} presents the 5-fold cross-validation results for three classes of
predictors: analytical baselines, linear regression models, and nonlinear gradient boosting
models. Among the FLOP-based baselines, MFU = 30\% provides the best fit, with
$R^2 = 0.31$ and MAE = 12.41\,h. This indicates that arithmetic estimates derived from model
size, token volume, GPU count, and assumed utilization contain useful signal, but explain
only a limited fraction of the wall-clock variance observed in production executions.

Although Calculon models individual training steps in more detail than
Eq. \eqref{eq:tempo_teorico}, it achieved $R^2=-0.51$, RMSE = 30.40\,h, and
MAE = 20.36\,h for end-to-end duration prediction. Its median predicted-to-observed duration ratio was 0.11, and 0.02 for multimodal runs, indicating substantial underestimation.

The underestimation is consistent with the difference between the workload modeled by Calculon and the target of this study. Calculon estimates optimization-step duration from compute, memory, and communication costs, whereas the observed target includes model loading, periodic evaluation, checkpoint persistence, and platform overhead. Thus, the reported Calculon metrics assess the adapted model as an end-to-end predictor in this dataset, not its accuracy for its intended use in step-level system analysis.

The linear models improve over the analytical baselines, but remain insufficient for precise
scheduling. Linear Regression and Ridge Regression reach $R^2 = 0.69 \pm 0.14$ and
$0.73 \pm 0.09$, respectively, but both keep MAE above 7\,h. This gap indicates that the
relationship between the available configuration features and wall-clock duration is not
well captured by a purely linear model.

The nonlinear gradient boosting models produce the largest performance gain. CatBoost
obtains the best mean metrics, with $R^2 = 0.98 \pm 0.01$, RMSE =
$3.52 \pm 0.78$\,h, and MAE = $1.71 \pm 0.33$\,h. XGBoost is close, reaching
$R^2 = 0.97 \pm 0.01$ and MAE = $1.95 \pm 0.32$\,h; the gaps between the two models are
within one standard deviation on every metric, so the data do not clearly separate them. The low fold-to-fold variation
indicates stable performance under the adopted cross-validation protocol. We select CatBoost as our best model, which has the lowest mean error on all
reported metrics, for the subsequent error-distribution and interpretability analyses.

\begin{figure}[t]
\centering
\includegraphics[width=0.54\linewidth]{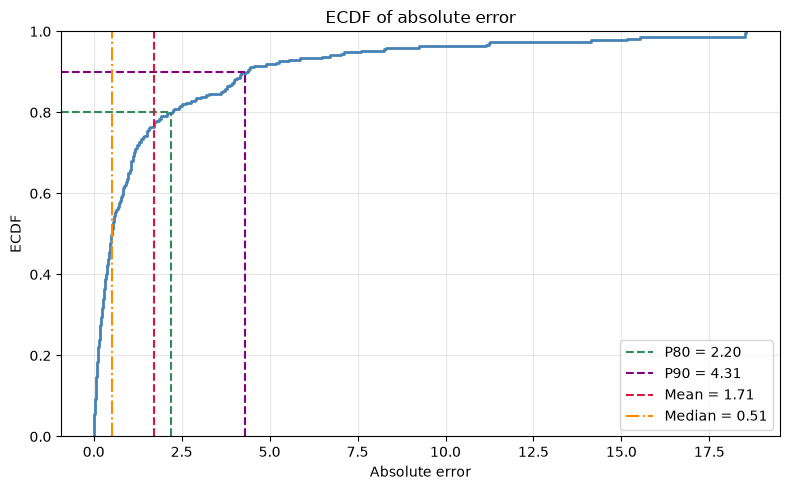}
\caption{Empirical cumulative distribution function of the out-of-fold absolute errors.}
\label{fig:ECDF_abs_error}
\end{figure}

The error distribution of the best model was analyzed using the complete set of 272
out-of-fold CatBoost predictions. Fig.~\ref{fig:ECDF_abs_error} shows the empirical
cumulative distribution function of the absolute errors. The median absolute error is
0.51\,h, while the mean absolute error is 1.71\,h, indicating that the global MAE is
influenced by a smaller number of high-error cases. In operational terms, 80\% of the
predictions have absolute error at most 2.20\,h, and 90\% have absolute error at most
4.31\,h. Because these thresholds are absolute, their practical relevance depends on the
duration of the corresponding jobs. We therefore next examine how prediction error varies
with observed training duration.

\begin{figure}[t]
\centering
\includegraphics[width=0.54\linewidth]{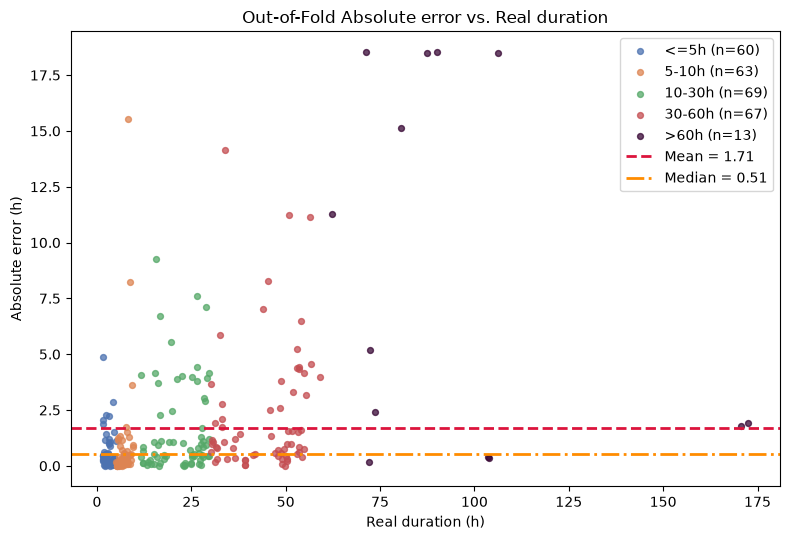}
\caption{Out-of-fold absolute error by real-duration range.}
\label{fig:error_duration}
\end{figure}

Fig.~\ref{fig:error_duration} and Table~\ref{tab:error_by_duration} relate these errors to the observed duration. Up to 60\,h, the median absolute error stays at or below about one hour in every range, while the P90 grows from 1.27--1.55\,h for jobs under 10\,h to 4.17\,h (10--30\,h) and 5.50\,h (30--60\,h). The $>$60\,h range shows the largest errors, but with only 13 executions it indicates a tail limitation rather than a stable estimate.

\begin{table}[t]
\centering
\caption{Out-of-fold absolute error, by duration range (5-fold CV).}
\label{tab:error_by_duration}
\renewcommand{\arraystretch}{1.2}
\footnotesize
\begin{tabular}{@{}lccc@{}}
\toprule
\textbf{Duration range (h)} & \textbf{Samples} & \textbf{MedAE (h)} & \textbf{P90 (h)} \\
\midrule
$[1.56,5]$    & 60 & 0.30  & 1.55 \\
$(5,10]$      & 63 & 0.18  & 1.27 \\
$(10,30]$     & 69 & 0.73  & 4.17 \\
$(30,60]$     & 67 & 1.06  & 5.50 \\
$(60,175)$         & 13 & 5.19  & 18.51 \\
\bottomrule
\end{tabular}
\end{table}

\begin{figure}[t]
\centering
\includegraphics[width=0.54\linewidth]{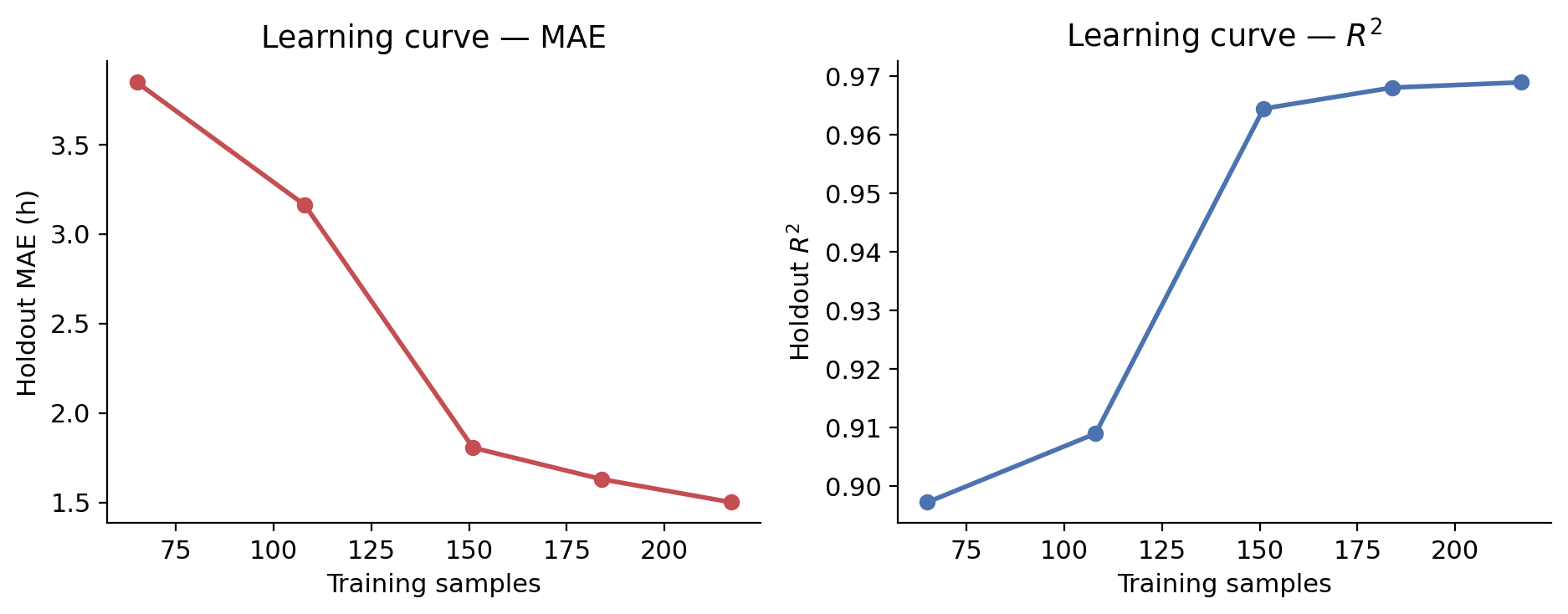}
\caption{CatBoost holdout MAE and $R^2$ across the evaluated training-set fractions using
a fixed 20\% holdout split.}
\label{fig:learning_curve}
\end{figure}

To examine the effect of data availability, Fig.~\ref{fig:learning_curve} presents the
CatBoost learning curve across the evaluated training-set fractions. Holdout MAE decreased
from 1.63\,h to 1.50\,h between the 85\% and 100\% fractions, suggesting that additional
training executions may further improve predictive performance.

\subsection{Feature Importance and Interpretability}\label{sec:interpretability}

\begin{figure}[t]
\centering
\includegraphics[width=0.54\linewidth]{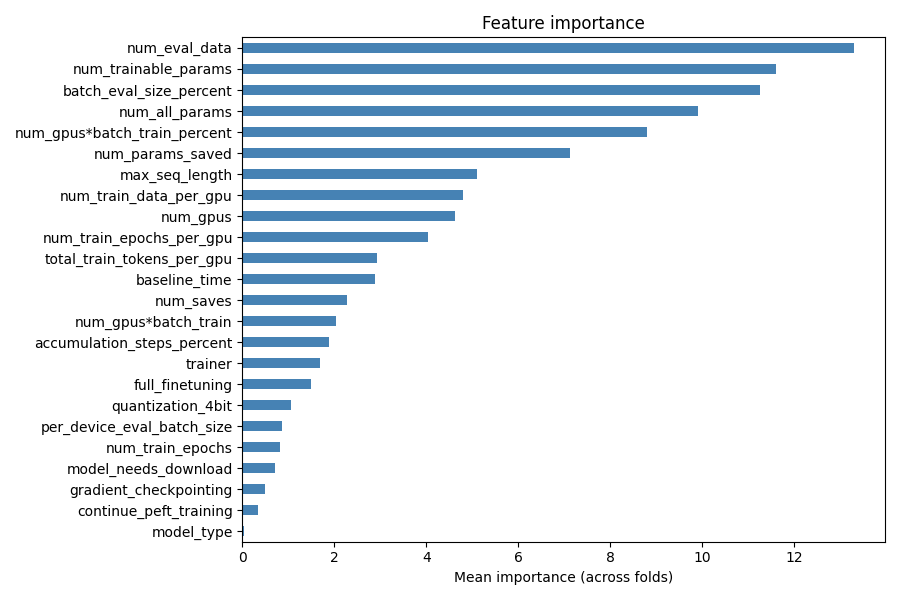}
\caption{Mean feature importance of the CatBoost model (PredictionValuesChange).}
\label{fig:importance}
\end{figure}

The mean feature importance of the CatBoost model, measured by \emph{PredictionValuesChange} \citep{yandex2024predictionvalueschangecatboost} and normalized to sum to 100 (Fig.~\ref{fig:importance}), concentrates in a few features, with a sharp drop after the fifth position.

The 11 highest-ranked variables combine training-load features and operational features.
\texttt{num\_trainable\_params}, \texttt{num\_all\_params},
\texttt{max\_seq\_length}, and \texttt{total\_train\_tokens\_per\_gpu} describe the
intrinsic computational load of the training loop. Their relevance is expected: larger
models, longer sequences, and larger per-GPU token volumes increase the cost of forward and
backward passes.

However, the ranking is not dominated by training-only variables. The most important
feature is \texttt{num\_eval\_data}, and other operational variables such as
\texttt{batch\_eval\_size\_percent} and \texttt{num\_params\_saved} also appear among the relevant predictors. These features describe
evaluation frequency, validation workload, and checkpoint persistence, i.e., components of
the end-to-end training pipeline that are not captured by a pure training-step cost model.
This supports the central formulation of the paper: wall-clock duration is determined not
only by model and dataset scale, but also by orchestration policies around evaluation and
artifact saving.

The importance of engineered ratio features also supports the feature construction strategy.
\texttt{batch\_eval\_size\_percent} and \texttt{num\_gpus*batch\_train\_percent} rank
above several raw configuration variables, indicating that proportional workload measures
capture execution behavior not represented by absolute counts alone. In this dataset, the
relationship between resource allocation and runtime is therefore conditional on the amount
of work assigned to each configuration, rather than being explained by the number of GPUs or
batch size in isolation.

\begin{figure}[t]
\centering
\includegraphics[width=0.48\linewidth]{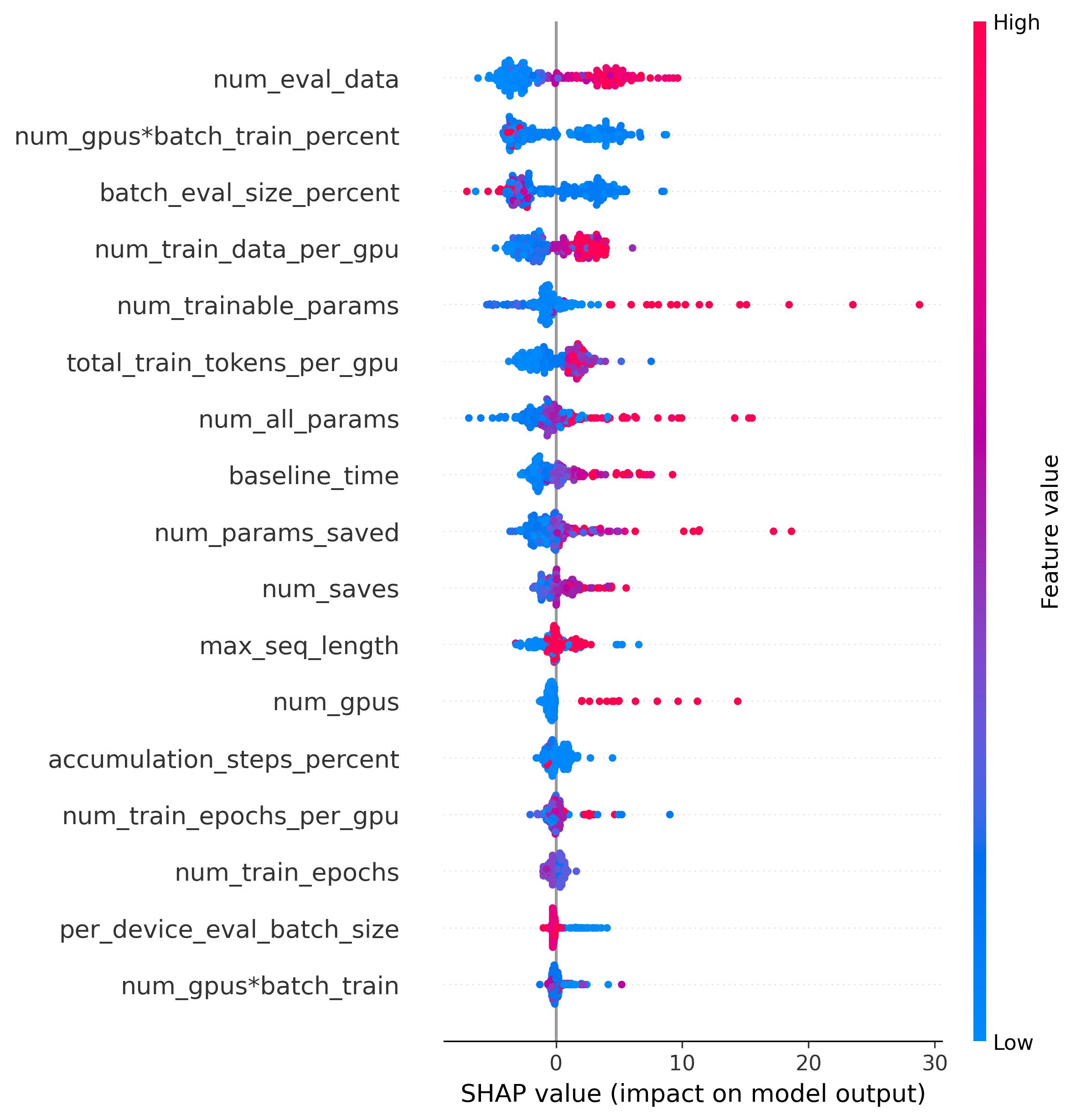}
\caption{SHAP values obtained for each out-of-fold prediction.}
\label{fig:shap}
\end{figure}

To complement the global importance ranking, SHAP values \cite{lundberg2017unified} were
computed for the CatBoost model. The beeswarm plot in Fig.~\ref{fig:shap} displays, for
each feature, the distribution of individual SHAP values across all observations, with point
color indicating the relative feature value (red = high, blue = low). High values of
\texttt{num\_eval\_data} consistently push predictions upward, indicating that the model
associates a larger validation load with a longer predicted wall-clock time. \texttt{num\_trainable\_params} shows a more
asymmetric pattern: most observations have small contributions, while very high values
produce large positive SHAP values, consistent with a nonlinear effect of trainable model
size. The positive contributions associated with high \texttt{num\_gpus} should not be
interpreted as GPUs increasing runtime by themselves; in the collected data, larger GPU
allocations are associated with larger-scale runs, so this feature acts partly as a proxy
for job scale.

\section{Conclusion}

This work presented a predictive approach for the end-to-end duration of fine-tuning jobs for generative language models in a real corporate GPU environment. Time estimates based only on operational FLOPs proved insufficient: the best FLOP-based baseline reached $R^2 = 0.31$ (MAE = 12.41 hours), and Calculon, extended here to parameter-efficient fine-tuning and modern attention kernels, accounts for a median of only 11\% of the observed wall-clock time, since evaluation, checkpointing, and loading fall outside its scope.

The modeling showed that machine learning models can capture overheads introduced by
distributed orchestration. Gradient boosting models substantially outperformed the
theoretical projection baseline and simpler regression models. CatBoost obtained the best results, with $R^2 = 0.98 \pm 0.01$ and MAE = $1.71 \pm 0.33$ hours in cross-validation, against 7.23 hours for Ridge Regression; the median absolute error was 0.51 hours, with 80\% of predictions within 2.20 hours and 90\% within 4.31 hours. The interpretability analysis showed that, for the studied configurations, evaluation and checkpoint-related variables rank among the most relevant predictors alongside model size and trainable-parameter volume, supporting the premise of Section~\ref{sec:introduction} that wall-clock duration depends heavily on work outside the training loop, not only on the nominal training workload. By reducing runtime uncertainty, the proposed regressor can assist job scheduling, GPU-capacity planning, idle-time reduction, and SLA-oriented resource allocation.

\subsection{Limitations and Future Work}
\label{sec:limitations}

The main limitations of this work concern scope and data. The predictor was trained only on SFT jobs, not considering other training and alignment strategies such as RLVR, RLHF, and DPO, and all runs used a single GPU type. The CatBoost model reported in Section~\ref{sec:predictor_training} is therefore calibrated to the H200-based infrastructure from which the dataset was collected and is not expected to generalize numerically to other GPU generations or GPU counts without retraining. The methodology itself (overhead-aware feature engineering, multicollinearity-aware selection, and the model-comparison protocol) is portable, but applying it requires representative execution logs from the target environment. A unified predictor for heterogeneous pools would also need GPU-specific descriptors, such as compute throughput, memory capacity and bandwidth, and interconnect topology.

A related limitation is that the 272 executions also cover duration ranges unevenly: runs above 60 hours form a sparse tail of only 13 samples, with wider error (Section~\ref{sec:model_comparison}), and the learning curve shows no clear plateau at the largest training fraction, so dataset size remains a limitation. Future developments should focus on:
\textbf{(i)} extending the feature set with hardware-specific descriptors and
validating the methodology on other GPU types and heterogeneous clusters; \textbf{(ii)} developing transfer-learning strategies to allow the predictor to adapt to configurations with few observations, including new hardware; \textbf{(iii)} extending the methodology to other training objectives; and \textbf{(iv)} prioritizing data collection in underrepresented regions of the operating space, i.e., very long executions.

\bibliography{refs}
\bibliographystyle{plainnat}

\clearpage

\appendix

\section{FFT-Equivalent peft\_r Derivation}
\label{ap:demonstracao}

Equation~\eqref{eq:lora_weights} states that the weight update in a LoRA-trained model is
defined by $W = W_0 + B \times A$, where $W_0 \in \mathbb{R}^{d \times k}$ is the frozen
initial weight matrix, $B \in \mathbb{R}^{d \times r}$ and $A \in \mathbb{R}^{r \times k}$
are the trainable matrices, $d$ and $k$ are the dimensions of the original weight matrix,
and $r$ is the rank (\param{peft\_r}).

The total number of trainable parameters in the LoRA model, $L$, corresponds to the sum of
the elements of $B$ and $A$:
\begin{equation}
\label{eq:num_params_lora}
    L = d \cdot r + r \cdot k = r(d + k).
\end{equation}

For the LoRA adjustment to be equivalent to Full Fine-Tuning (FFT), $L$ must equal the
total number of model parameters, $P$:
\begin{equation}
    \label{eq:total_weights}
    P = d \cdot k,
\end{equation}
i.e., $L = P$. Assuming $W_0$ is square ($d = k$), we have $P = d^2$, therefore
$d = \sqrt{P}$. Substituting in \eqref{eq:num_params_lora} with $d = k$:
\begin{align}
    r(d + k) &= P \notag \\
    r \cdot 2d  &= P \notag \\
    r \cdot 2\sqrt{P} &= P,
\end{align}
which yields the FFT-equivalent rank:
\begin{equation}
    \label{eq:r_fft}
    r = \frac{\sqrt{P}}{2}.
\end{equation}

This FFT-equivalent rank approximation is used as the \param{peft\_r} feature for FFT
training runs in the dataset.

\section{Feature Formulas}
\label{ap:formulas_features}

Table~\ref{tab:formulas_apendice} presents the formulas used to derive each of the engineered features mentioned in Table~\ref{tab:features_criadas}.

\renewcommand{\arraystretch}{1.7}
\setlength{\tabcolsep}{4pt}

\begin{table}[t]
\centering
\caption{Calculation formulas for engineered features.}
\footnotesize
\label{tab:formulas_apendice}
\begin{tabularx}{\linewidth}{lX}
\toprule
\textbf{Feature} & \textbf{Formula} \\
\midrule
\param{num\_train\_epochs} &
  $\dfrac{\texttt{max\_steps}\cdot\texttt{per\_device\_train\_batch\_size}\cdot\texttt{gradient\_accumulation\_steps}}{\texttt{len\_train}}$ \\[8pt]
\param{peft\_r} (FFT approx.) &
  $\dfrac{\sqrt{P}}{2}$ (see Appendix~\ref{ap:demonstracao}) \\[6pt]
\param{num\_steps} &
  $\dfrac{\texttt{len\_train}\cdot\texttt{num\_train\_epochs}}{\texttt{per\_device\_train\_batch\_size}\cdot\texttt{gradient\_accumulation\_steps}}$ \\[8pt]
\param{num\_train\_data} &
  $\texttt{num\_train\_epochs}\cdot\texttt{len\_train}$ \\[4pt]
\param{num\_train\_data\_per\_gpu} &
  $\dfrac{\texttt{num\_train\_data}}{\texttt{num\_gpus}}$ \\[8pt]
\param{num\_train\_epochs\_per\_gpu} &
  $\dfrac{\texttt{num\_train\_epochs}}{\texttt{num\_gpus}}$ \\[8pt]
\param{num\_eval\_cycles} (auxiliary) &
  $\left\lfloor\dfrac{\texttt{num\_steps}}{\texttt{eval\_steps}}\right\rfloor - \left\lfloor\dfrac{\texttt{eval\_delay}-1}{\texttt{eval\_steps}}\right\rfloor$ \\[10pt]
\param{num\_eval\_data} &
  $\texttt{len\_eval}\cdot \texttt{num\_eval\_cycles}$ \\[4pt]
\param{num\_saves} &
  $\left\lfloor \dfrac{\texttt{num\_steps}}{\texttt{save\_steps}} \right\rfloor$ \\[8pt]
\param{num\_params\_saved} &
  $\texttt{num\_saves}\cdot\texttt{num\_trainable\_params}$ \\[4pt]
\param{batch\_eval\_size\_percent} &
  $\dfrac{\texttt{per\_device\_eval\_batch\_size}}{\texttt{num\_eval\_data}}$ \\[8pt]
\param{batch\_train\_size\_percent} &
  $\dfrac{\texttt{per\_device\_train\_batch\_size}}{\texttt{num\_train\_data}}$ \\[8pt]
\param{accumulation\_steps\_percent} &
  $\dfrac{\texttt{gradient\_accumulation\_steps}}{\texttt{num\_train\_data}}$ \\[8pt]
\param{num\_gpus*batch\_train} &
  $\texttt{num\_gpus}\cdot\texttt{per\_device\_batch\_train}$ \\[4pt]
\param{num\_gpus*batch\_train\_percent} &
  $\texttt{num\_gpus}\cdot\texttt{batch\_train\_size\_percent}$ \\[4pt]
\param{total\_train\_tokens} &
  $\texttt{num\_train\_epochs}\cdot\texttt{train\_tokens}$ \\[4pt]
\param{total\_train\_tokens\_per\_gpu} &
  $\dfrac{\texttt{total\_train\_tokens}}{\texttt{num\_gpus}}$ \\[8pt]
\param{total\_eval\_tokens} &
  $\texttt{num\_eval\_cycles} \cdot \texttt{eval\_tokens}$ \\[4pt]
\param{total\_tokens} &
  $\texttt{total\_train\_tokens}+\texttt{total\_eval\_tokens}$ \\[4pt]
\param{total\_tokens\_per\_gpu} &
  $\dfrac{\texttt{total\_tokens}}{\texttt{num\_gpus}}$ \\[8pt]
\param{baseline\_time} &
  $\dfrac{6\cdot\texttt{num\_all\_params}\cdot 10^{9}\cdot\texttt{total\_tokens}}{\texttt{num\_gpus}\cdot\text{FLOPS}_{\text{peak}}\cdot 0.45\cdot 3600}$, with $\text{FLOPS}_{\text{peak}}=989$ TFLOPS \\[10pt]
\bottomrule
\end{tabularx}
\end{table}

\newpage

\section{Feature Selection and Hyperparameter Results}
\label{ap:fs_hiperparams}

\subsection{Selected Features}

Table~\ref{tab:selected_features} shows which features each model uses. Linear and Ridge
Regression share one feature set, and XGBoost and CatBoost share another; a check mark
indicates that the feature belongs to the set. All sets were selected using permutation
importance from subset FS2.

\begin{table}[!t]
\centering
\caption{Features selected for each group of models after permutation importance filtering.
A check mark means the feature is in the model's final feature set.}
\label{tab:selected_features}
\footnotesize
\setlength{\tabcolsep}{5pt}
\renewcommand{\arraystretch}{1.05}
\begin{tabular}{@{}lcc@{}}
\toprule
\textbf{Feature} & \textbf{\shortstack{Linear/\\Ridge}} & \textbf{\shortstack{XGBoost/\\CatBoost}} \\
\midrule
\texttt{accumulation\_steps\_percent}        &            & \checkmark \\
\texttt{baseline\_time}     & \checkmark & \checkmark \\
\texttt{batch\_eval\_size\_percent}          & \checkmark & \checkmark \\
\texttt{batch\_train\_size\_percent}         & \checkmark &            \\
\texttt{continue\_peft\_training}            & \checkmark & \checkmark \\
\texttt{full\_finetuning}                    & \checkmark & \checkmark \\
\texttt{gradient\_checkpointing}             & \checkmark & \checkmark \\
\texttt{max\_seq\_length}                    &            & \checkmark \\
\texttt{model\_needs\_download}              & \checkmark & \checkmark \\
\texttt{model\_type}                         &            & \checkmark \\
\texttt{num\_all\_params}                    & \checkmark & \checkmark \\
\texttt{num\_eval\_data}                     & \checkmark & \checkmark \\
\texttt{num\_gpus}                           & \checkmark & \checkmark \\
\texttt{num\_gpus*batch\_train}              &            & \checkmark \\
\texttt{num\_gpus*batch\_train\_percent}     &            & \checkmark \\
\texttt{num\_params\_saved}                  & \checkmark & \checkmark \\
\texttt{num\_saves}                          &            & \checkmark \\
\texttt{num\_steps}                          & \checkmark &            \\
\texttt{num\_train\_data\_per\_gpu}          & \checkmark & \checkmark \\
\texttt{num\_train\_epochs}                  & \checkmark & \checkmark \\
\texttt{num\_train\_epochs\_per\_gpu}        &            & \checkmark \\
\texttt{num\_trainable\_params}              & \checkmark & \checkmark \\
\texttt{per\_device\_eval\_batch\_size}      &            & \checkmark \\
\texttt{per\_device\_train\_batch\_size}     & \checkmark &            \\
\texttt{quantization\_4bit}                  & \checkmark & \checkmark \\
\texttt{total\_train\_tokens}                & \checkmark &            \\
\texttt{total\_train\_tokens\_per\_gpu}      &            & \checkmark \\
\texttt{trainer}                             & \checkmark & \checkmark \\
\midrule
\textbf{Total}                               & 19         & 24         \\
\bottomrule
\end{tabular}
\end{table}

\begin{table}[!t]
\centering
\caption{Hyperparameter search space (Grid Search) for each model.}
\label{tab:grid_search_space}
\renewcommand{\arraystretch}{1.1}
\footnotesize
\begin{tabular}{@{}ll@{}}
\toprule
\multicolumn{2}{c}{\textbf{Ridge Regression} (7 combinations)} \\
\midrule
\texttt{alpha} & $\{0.001, 0.01, 0.1, 1, 10, 100, 1000\}$ \\
\midrule
\multicolumn{2}{c}{\textbf{XGBoost} (960 combinations)} \\
\midrule
\texttt{n\_estimators}     & $\{100, 300, 500, 800\}$ \\
\texttt{max\_depth}        & $\{3, 4, 5, 6, 8\}$ \\
\texttt{learning\_rate}    & $\{0.02, 0.05, 0.08, 0.1\}$ \\
\texttt{min\_child\_weight} & $\{1, 5, 10\}$ \\
\texttt{subsample}         & $\{0.7, 0.9\}$ \\
\texttt{colsample\_bytree} & $\{0.7, 0.9\}$ \\
\midrule
\multicolumn{2}{c}{\textbf{CatBoost} (2,160 combinations)} \\
\midrule
\texttt{iterations}        & $\{100, 300, 500, 800\}$ \\
\texttt{depth}             & $\{3, 4, 5, 6, 8\}$ \\
\texttt{learning\_rate}    & $\{0.02, 0.05, 0.08, 0.1\}$ \\
\texttt{l2\_leaf\_reg}     & $\{1, 3, 5\}$ \\
\texttt{random\_strength}  & $\{0.25, 0.5, 1.0\}$ \\
\texttt{border\_count}     & $\{32, 128, 256\}$ \\
\bottomrule
\end{tabular}
\end{table}

\begin{table}[!t]
\centering
\caption{Final hyperparameters selected by grid search for each model.}
\label{tab:hp_final}
\footnotesize
\renewcommand{\arraystretch}{1.05}
\begin{tabular}{c}
\toprule
\textbf{Ridge Regression} \\
\midrule
\texttt{alpha=10} \\
\toprule
\textbf{XGBoost} \\
\midrule
\texttt{n\_estimators=800} \\
\texttt{max\_depth=4} \\
\texttt{learning\_rate=0.05} \\
\texttt{min\_child\_weight=1} \\
\texttt{subsample=0.9} \\
\texttt{colsample\_bytree=0.7} \\
\toprule
\textbf{CatBoost} \\
\midrule
\texttt{iterations=800} \\
\texttt{depth=6} \\
\texttt{learning\_rate=0.05} \\
\texttt{l2\_leaf\_reg=1} \\
\texttt{random\_strength=1.0} \\
\texttt{border\_count=32} \\
\bottomrule
\end{tabular}
\end{table}

The following features, listed in Tables~\ref{tab:features_extraidas}
and~\ref{tab:features_criadas}, were available but are not part of either final feature set:
\texttt{len\_train}, \texttt{len\_eval}, \texttt{gradient\_accumulation\_steps},
\texttt{max\_steps}, \texttt{eval\_steps}, \texttt{eval\_delay}, \texttt{save\_steps},
\texttt{peft\_r}, \texttt{peft\_target\_modules}, \texttt{num\_train\_data},
\texttt{total\_eval\_tokens}, and \texttt{total\_tokens}.

\subsection{Hyperparameter Search and Final Configurations}

Table~\ref{tab:grid_search_space} lists the search spaces explored by the exhaustive Grid
Search for XGBoost and CatBoost. Ridge Regression has a single hyperparameter to tune,
\texttt{alpha}, whose search space comprised 7 values:
$\{0.001, 0.01, 0.1, 1, 10, 100, 1000\}$. The final configurations, selected by the lowest
MAE under 5-fold stratified cross-validation, are shown in Table~\ref{tab:hp_final}. Linear
Regression has no hyperparameters to tune and is omitted.

\end{document}